\documentclass[11pt,onecolumn]{minimax}
\usepackage{float}
\usepackage{placeins}
\DeclareMathOperator{\Cov}{Cov}

\newcommand{\batchavg}[1]{\langle #1\rangle_{\mathcal B}}
\newcommand{\gm}{\mathrm{GEMTA}}
\newcommand{\avgturn}{\mathrm{mean}}

\definecolor{linkblue}{HTML}{205976}
\newcommand{\manuscripttitle}{Reasoning Geometry Guides Agentic~Reinforcement~Learning}
\newcommand{\manuscriptauthors}{Yanbiao Ma, Zhe Qian, Yashu Liu, Ling Huang, Mingmian Wang, Hongyue Chen, Hehan Li, Hanmeng Liu, Xiaohu Ren, Jiqing Sun, Peizhi Xu, Jiazheng Sun, Guorun Yao, Xitin Wang, Ji-Rong Wen}
\hypersetup{pdftitle={\manuscripttitle},pdfauthor={\manuscriptauthors},linkcolor=linkblue,urlcolor=linkblue,citecolor=linkblue}
\fancypagestyle{firststyle}{%
  \fancyhf{}%
  \fancyhead[L]{\includegraphics[height=28pt]{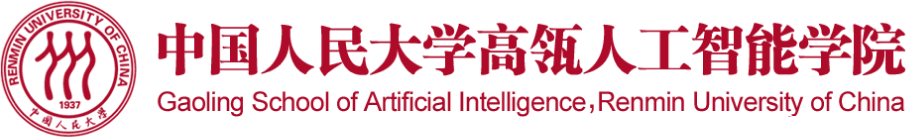}}%
}

\newcounter{algorithm}
\newcounter{extendedfigure}
\title{\manuscripttitle}
\makeatletter
\newcommand{\affmark}[1]{\raisebox{0.56ex}{\fontsize{7}{7}\selectfont #1}}
\def\@author{%
  \setlength{\parskip}{0pt}%
  \vspace{-3pt}%
  {\normalfont\bfseries\fontsize{9.2pt}{11.15pt}\selectfont
   \advance\rightskip by -24pt%
   Yanbiao~Ma\affmark{1}, Zhe~Qian\affmark{1}, Yashu~Liu\affmark{2}, Ling~Huang\affmark{2}, Mingmian~Wang\affmark{1}, Hongyue~Chen\affmark{3}, Hehan~Li\affmark{4},\\
   Hanmeng~Liu\affmark{4}, Xiaohu~Ren\affmark{4}, Jiqing~Sun\affmark{4}, Peizhi~Xu\affmark{4}, Jiazheng~Sun\affmark{5}, Guorun~Yao\affmark{6}, Xitin~Wang\affmark{1}, Ji-Rong~Wen\affmark{1}\par}%
  \vspace{2pt}%
  {\normalfont\fontsize{8.5pt}{9.5pt}\selectfont
   \affmark{1}Gaoling School of Artificial Intelligence, Renmin University of China\quad
   \affmark{2}Bairong Inc.\\
   \affmark{3}University of Electronic Science and Technology of China\quad
   \affmark{4}Baidu, Inc.\\
   \affmark{5}Tianjin University\quad
   \affmark{6}The Hong Kong University of Science and Technology\par}%
  \vspace{1pt}%
  {\normalfont\footnotesize\itshape Correspondence to Yanbiao Ma (\href{mailto:ybma1998@ruc.edu.cn}{\textcolor{black}{ybma1998@ruc.edu.cn}})\par}%
  \vspace{-17pt}%
}
\makeatother
\renewcommand{\abscontent}{\noindent\parbox{\linewidth}{\absfont\theabstract}\par}
\begin{abstract}
\textbf{Abstract.}\enspace Reinforcement learning with verifiable outcomes allows language models to learn from task success and failure. Sparse terminal rewards, however, give little indication of which intermediate decisions contributed to either outcome. Step-level supervision provides more detailed feedback, but human annotations are costly and difficult to reuse across tasks. Dimensional compression and information volume in a model's internal representations provide a way to measure reasoning ability without reference answers. \textbf{Can a geometric measure that distinguishes reasoning ability across models also guide credit assignment among successive decisions within a single model?} To test this possibility, we introduce Geometry-Modulated Turn-level Advantages (GEMTA) for multi-turn tool use. We first compute a relative advantage from the verifiable returns of trajectories sampled for the same task. We then use the manifold geometry of the reasoning segment before each tool call to adjust the magnitude of the advantage for that turn. This requires no human annotations of intermediate steps. In trajectories with above-average returns, steps with geometric scores above the initial reference value receive stronger positive reinforcement. In trajectories with below-average returns, these steps receive a smaller penalty. We evaluated two model families on six benchmarks for multi-turn agent interaction. GEMTA outperformed both the base policy and outcome-only reinforcement learning in all twelve evaluations. The largest gain over outcome-only training was 10.24 points. On all four benchmarks with token counts, one model produced shorter outputs despite having no explicit length penalty during training. Output token counts fell by up to 40.3\% relative to the base policy. These results indicate that the geometry used to measure a model's reasoning ability can also provide a credit signal for individual decisions. A language model can thus use its own reasoning process to learn from terminal rewards without human step annotations.
\end{abstract}

\begin{document}
\maketitle

\medskip
\noindent\begin{minipage}{\linewidth}
\centering
\phantomsection\label{fig:benchmark-overview}
\includegraphics[width=\linewidth]{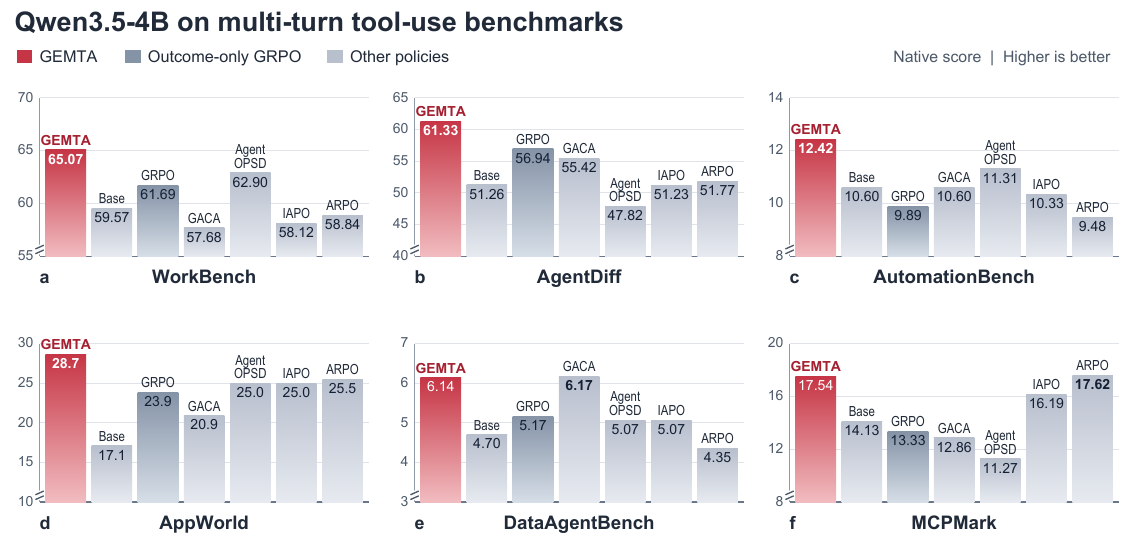}
\renewcommand{\figurename}{Figure}
\captionof*{figure}{\textbf{GEMTA ranks first on four of six benchmarks with Qwen3.5-4B.}
Each panel compares seven policies. MCPMark covers three domains. GEMTA scored above both the base policy and outcome-only GRPO on all six benchmarks. GACA scored highest on DataAgentBench and ARPO on MCPMark. Bold values mark the highest score. Axis breaks indicate nonzero origins.}
\end{minipage}

\clearpage
\begingroup
\fontsize{10.35pt}{12.25pt}\selectfont
\section{Introduction}
A central problem in research on artificial intelligence, and on intelligence more broadly, is how to measure intelligence from final task scores. The score alone tells us little about the relative contributions of reasoning ability, memorized knowledge, statistical shortcuts and familiarity with the benchmark\textsuperscript{1--3}. Two tests can help establish whether an internal measure captures the structure of intelligent computation. The first concerns predictive validity. Can observations of a system as it solves problems predict its performance on independent tasks without access to reference answers? The second, more demanding test concerns interventional validity. \textbf{Does using the measure to guide learning improve the system's ability to solve external tasks?} Most studies of representations and mechanistic interpretability\textsuperscript{4,5} address the first question. Few test whether the internal structure they identify can in turn guide learning.

From a dynamical perspective, reasoning in a large language model (LLM) follows a structured trajectory through a high-dimensional space of hidden states\textsuperscript{6,7}. During coherent reasoning, trajectories spontaneously organize and concentrate on low-dimensional manifolds. Low dimension alone does not guarantee reliable reasoning. Excessive compression can erase semantic diversity, leading to repetition and stalled reasoning. Effective reasoning occupies a range constrained by two competing geometric requirements. Reasoning trajectories tend to concentrate on manifolds of low intrinsic dimension. After compression, they must also retain enough information volume for representations to vary along the remaining directions\textsuperscript{8,9}. \textbf{Across models, these two features characterize differences in reasoning ability without reference answers\textsuperscript{10}.}

Predicting reasoning ability from geometric differences across models does not establish that the same measure can guide learning. Pretraining scale, architecture and training data may all influence both representation geometry and task performance. Consider a single policy generating a multi-step trajectory with these factors held fixed. Do geometric differences before successive decisions still carry useful information? Testing interventional validity requires using step-level geometry to train the policy, then evaluating the trained model on external tasks. \textbf{To establish a role in step-level credit assignment, we must also test whether the gain depends on matching each signal to the decision that produced it.}

Multi-turn tool use provides a natural setting for this test. In these agentic reinforcement learning tasks, a language model selects a tool based on the goal and its observations. It then uses the response from the environment to decide what to do next. Reinforcement learning with verifiable outcomes can use task returns to improve a policy\textsuperscript{11,12}. In group relative policy optimization (GRPO) with trajectory-level advantages, however, every turn in a trajectory shares the same advantage\textsuperscript{12}. For example, an agent may correctly locate a record in one turn and write to the wrong field in the next. The terminal return records the failure but provides little basis for distinguishing the contributions of the two decisions. This is the problem of temporal credit assignment in multi-turn interaction\textsuperscript{14}. A process reward model (PRM) trained with human supervision can provide step-level feedback\textsuperscript{15}. The labels are costly to obtain and difficult to reuse across environments. \textbf{Each tool call offers a clear boundary at which to observe the agent's own reasoning.} We can extract the reasoning segment before the call and measure its geometry before the agent receives feedback for that turn. After training with these geometric signals, the external environment can test whether the agent has become better at completing tasks.

\textbf{We therefore introduce Geometry-Modulated Turn-level Advantages (GEMTA), which uses the manifold geometry of reasoning for turn-level credit assignment in agentic reinforcement learning.} The relative return of each trajectory for a given task determines the sign of its advantage. The geometric measure before each action adjusts the magnitude of the advantage for that turn. Even in a trajectory with a below-average return, a step with a geometric score above the initial reference value receives a smaller penalty. Across two model families and six multi-turn interaction benchmarks, GEMTA outperformed both the base policy and outcome-only GRPO. On Qwen3.5-4B, for example, GEMTA scored highest on four of the six benchmarks (\hyperref[fig:benchmark-overview]{first-page overview}). On the four benchmarks with token counts for this model, outputs also became shorter despite the absence of an explicit length penalty. Ablations showed that combining dimensional compression and information volume gave better training outcomes than using either alone. We then kept every geometric score within each trajectory and shuffled only its assignment to an action. The resulting policy scored lower on all six benchmarks than the policy trained with the original assignments. These results provide evidence for the interventional validity of reasoning geometry. \textbf{A geometric measure that characterizes reasoning ability across models can also provide a learning signal at the level of a single decision.} The external environment need only evaluate the whole attempt. The agent can then use variation in its own reasoning to improve multi-step decisions without human step annotations.

\par\endgroup
\clearpage
\section{Results}

\subsection{Reasoning geometry for turn-level credit}

The geometry of representations during problem solving can be used to measure a language model's reasoning ability. For a common set of inputs, we record hidden states as each model generates a reasoning sequence\textsuperscript{13}. The intrinsic dimension $D_{\mathrm{stim}}$ estimates the effective number of directions of local variation. The information volume $V$ measures how far the representations spread along those directions. Comparisons across models also account for the representational capacity of their static vocabulary embeddings, measured by the intrinsic dimension $D_{\mathrm{world}}$. Together, these three measurements yield a model-level geometric score\textsuperscript{10}.
\[
 \mathcal H=\log(D_{\mathrm{world}})\,V\exp(-0.1D_{\mathrm{stim}}).
\]
At a given representational capacity, a reasoning trajectory scores higher if its dimension is lower and it retains a large information volume. Computing the score requires no reference answers. On each independent reasoning benchmark reported previously, the Spearman rank correlation between this score and model performance exceeded $0.9$. This finding supports the predictive validity of the measure\textsuperscript{10}.

\begin{figure}[!htbp]
\centering
\includegraphics[width=\linewidth,height=0.54\textheight,keepaspectratio]{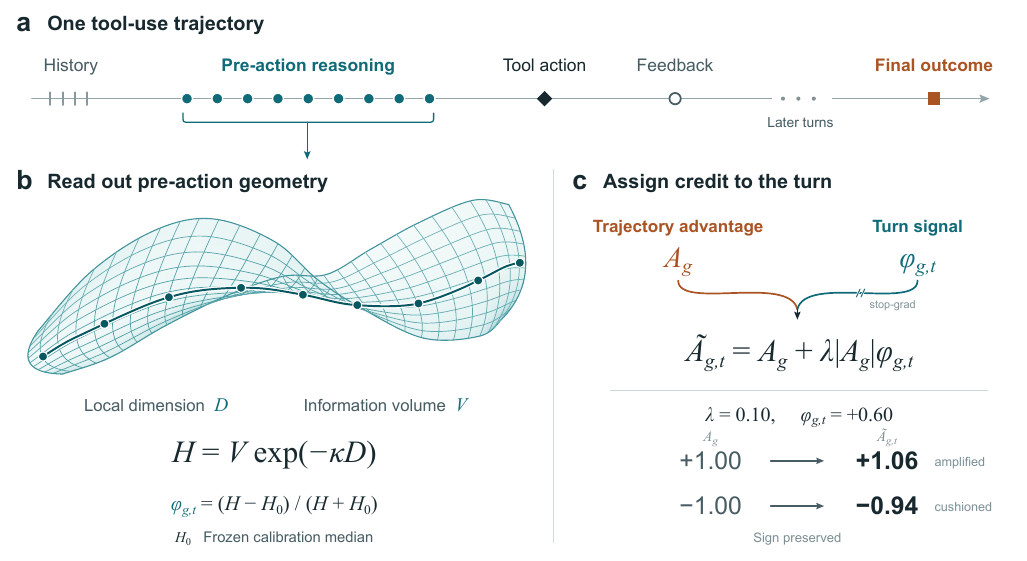}
\caption{\textbf{GEMTA uses the geometry of pre-action reasoning for turn-level credit assignment.}
\textbf{a}, GEMTA measures reasoning before each tool call. Feedback follows the action, and the return evaluates the whole trajectory.
\textbf{b}, Intrinsic dimension $D$ and information volume $V$ give $H=V\exp(-\kappa D)$. Comparison with the median score $H_0$ of valid segments at initial calibration gives the turn signal $\phi_{g,t}$.
\textbf{c}, Relative return sets the advantage sign. A positive signal strengthens reinforcement or softens a penalty. At $\lambda=0.1$ and $\phi_{g,t}=0.6$, advantages of $+1$ and $-1$ become $+1.06$ and $-0.94$, respectively.}
\label{fig:fig1}
\end{figure}

To test interventional validity, we use geometric information in the policy updates of a single model and examine whether its performance on external tasks improves. For this purpose, we introduce \mbox{GEMTA} (Geometry\mbox{-}Modulated Turn-level Advantages). In multi-turn tool use, each call defines a decision turn. Under a given sampling policy, the static vocabulary embeddings are shared across turns. The dimension and information volume of the reasoning segment before each call can vary with the decision. \textbf{GEMTA derives a trajectory advantage from verifiable task returns and uses these two geometric quantities to adjust its magnitude at each turn.} This assigns credit across turns without human step annotations (Fig.~\ref{fig:fig1}).

\noindent\textbf{Following one training batch.}
Algorithm~\ref{alg:gemta} combines one advantage per trajectory with one reading per eligible tool turn. They meet in Eq.~\eqref{eq:gemta-advantage}, which determines the weight of each generated token.

\noindent\textbf{Trajectory sampling and group-relative advantages.}
For each task $x$, a snapshot of the sampling policy $\pi_{\mathrm{old}}$ generates one trajectory in each of $G=8$ independent environment instances. All instances start from the same state. Temperature and top-$p$ are both $1.0$, with no top-$k$ truncation. At turn $t$ of trajectory $g$, the model generates a sequence $y_{g,t}$ conditioned on the history $h_{g,t}$. The history contains the task instructions, previous outputs and observations from the environment. If the model calls a tool, the environment executes the action and adds the returned observation to the history for the next turn. The model can also end the interaction by giving a final answer directly.

Turn-level credit assignment first requires an assessment of the whole trajectory relative to other attempts at the same task. We convert the environmental feedback into a trajectory return. The success indicator $S_g\in\{0,1\}$ records whether the final goal was achieved. Partial credit $P_g\in[0,1]$ distinguishes attempts that reach different degrees of completion. The error cost $C_g\in[0,1]$ captures the cost of erroneous actions. Rewarding success and partial completion and deducting the error cost gives
\begin{equation}
 R_g=S_g+0.5P_g-0.1C_g .
 \label{eq:gemta-reward}
\end{equation}
In Eq.~\eqref{eq:gemta-reward}, the error cost is usually the fraction of tool calls that are invalid. Let $N_{\mathrm{invalid}}$ and $N_{\mathrm{total}}$ denote the invalid and total call counts, respectively. Then
\[
 C_g=\min\!\left(1,\frac{N_{\mathrm{invalid}}}{\max(1,N_{\mathrm{total}})}\right).
\]
If the environment detects a side effect specified by the task, $C_g$ can be set to $1$. A fully successful trajectory with $P_g=1$ and $C_g=0$ receives $R_g=1.5$.

The return gives an absolute score for an attempt. To determine whether to reinforce or suppress that trajectory, we follow GRPO\textsuperscript{12}. We compare its return with the mean $\mu_R$ over the $G$ trajectories for the same task and normalize by their population standard deviation $\sigma_R$.
\begin{equation}
 \begin{gathered}
 \mu_R=\frac{1}{G}\sum_{g=1}^G R_g,\qquad
 \sigma_R=\sqrt{\frac{1}{G}\sum_{g=1}^G(R_g-\mu_R)^2},\\
 A_g=\frac{R_g-\mu_R}{\sigma_R+10^{-6}} .
 \end{gathered}
 \label{eq:gemta-group}
\end{equation}
For example, even if no attempt fully succeeds, a trajectory that completes more of the task can still have a positive advantage. Equation~\eqref{eq:gemta-group} requires no value function estimate. The resulting $A_g$ is the initial advantage shared by all turns of the trajectory. We next use geometric measurements before each action to determine the size of the adjustment for each turn.

\noindent\textbf{Representation geometry before an action.}
Before updating the parameters, we replay each turn's history and generated sequence under $\pi_{\mathrm{old}}$ with gradients disabled. On turns with a tool action, we take the reasoning tokens after the opening reasoning marker and before the closing reasoning marker or the start of the tool call. In generation order, we extract the hidden state of each token after the final layer normalization and before the output head. These states form $X_{g,t}\in\mathbb R^{T\times d}$, where $T$ is the number of reasoning tokens and $d$ is the hidden dimension. The task history conditions every hidden state. Only the current reasoning tokens enter the point cloud. We exclude boundary markers, tool names, arguments, code, observations and the final answer (Fig.~\ref{fig:fig1}a).

For a segment with $T\geq8$, let $x_i$ denote the hidden state of token $i$. Centering across tokens gives
\[
 \bar x=\frac{1}{T}\sum_{j=1}^T x_j,\qquad z_i=x_i-\bar x .
\]
Let $\mathcal N_i$ be the $k$ nearest Euclidean neighbors of $z_i$ among the other tokens in the same segment. With center $q=z_i$, the neighborhood radius $r_i$ is the distance to the $k$th neighbor.
\[
 k=\min(20,T-1),\qquad r_i=\max_{w\in\mathcal N_i}\|w-q\|_2,\qquad
 \mathcal S_i=\mathcal N_i\cup\{q\}.
\]

Local distance statistics can estimate intrinsic dimension\textsuperscript{16,17}. The estimator of intrinsic dimensionality in tight localities (TLE) uses pairs of points in the neighborhood\textsuperscript{16}. Starting at $u$, the center of a ball moves on a straight line towards $q$ while its radius grows from zero to $r_i$. Let $s_i(u,v)$ be the radius at which the ball first covers $v$, divided by $r_i$. For $u\ne v$, its Euclidean expression is
\begin{equation}
 \begin{gathered}
 a=r_i^2-\|q-u\|_2^2,\qquad h=(q-u)^\top(v-u),\qquad c=\|v-u\|_2^2,\\
 s_i(u,v)=
 \begin{cases}
 \displaystyle\frac{c}{\sqrt{h^2+ac}+h}, & h\geq0,\\[4pt]
 \displaystyle\frac{\sqrt{h^2+ac}-h}{a}, & h<0 .
 \end{cases}
 \end{gathered}
 \label{eq:gemta-tle-distance}
\end{equation}
The two expressions give the same nonnegative root. Choosing the expression by the sign of $h$ avoids subtracting nearly equal numbers. If $u$ lies on the neighborhood boundary, $a=0$ and the expression reduces to $s_i=c/(2h)$. The distance from a point to itself is zero.

For each pair of distinct points $u,v$ in $\mathcal S_i$, we compute the normalized distances to $v$ from both $u$ and its reflection $2q-u$ about the center. Following the summation convention in Eq.~(6) of ref.~10, we take the local intrinsic dimension at token $i$ to be
\begin{equation}
 \widehat d_i=-\left[
 \frac{1}{|\mathcal S_i|^2}
 \sum_{\substack{u,v\in\mathcal S_i\\u\ne v}}
 \bigl(\log s_i(u,v)+\log s_i(2q-u,v)\bigr)
 \right]^{-1}.
 \label{eq:gemta-tle-local}
\end{equation}
The sum runs over ordered pairs. We specify the segment dimension using the aggregation in Eq.~(8) of ref.~10. We give equal weight to the local estimates for all tokens in the turn.
\begin{equation}
 D_{g,t}=\frac{1}{T}\sum_{i=1}^T\widehat d_i .
 \label{eq:gemta-tle}
\end{equation}
The normalization over point pairs and the segment mean are conventions inferred from the published geometric measure for the purpose of reproduction. The training implementation notes confirm the neighborhood selection and the use of TLE. If a degenerate neighborhood or an invalid logarithm prevents a finite dimension estimate, we apply the rule for invalid segments described below.

We arrange the vectors $z_i$ as the rows of $Z\in\mathbb R^{T\times d}$ and compute the information volume $V_{g,t}$ as half a log determinant. Combining it with $D_{g,t}$ gives the geometric score $H_{g,t}$ for the turn (Fig.~\ref{fig:fig1}b).
\begin{equation}
 \begin{aligned}
 V_{g,t}&=\tfrac12\log\det\!\left(I_d+\tfrac dT Z^\top Z\right)
         =\tfrac12\log\det\!\left(I_T+\tfrac dT ZZ^\top\right),\\
 H_{g,t}&=V_{g,t}\exp(-\kappa D_{g,t}),\qquad \kappa=0.1 .
 \end{aligned}
 \label{eq:gemta-geometry}
\end{equation}
We compute the determinant in token space when $T<d$ and in feature space otherwise. We use a Cholesky factorization $M=LL^\top$ of the selected matrix and compute the geometric score in log space to reduce underflow.
\[
 V_{g,t}=\sum_i\log L_{ii},\qquad \log H_{g,t}=\log V_{g,t}-\kappa D_{g,t}.
\]
The score decays with dimension and also depends on information volume. Two segments with equally low dimension can therefore receive different scores if their representations differ in how far they spread.

\noindent\textbf{Initial calibration.}
The Qwen implementation calibrates $H_0$ on the first batch of training trajectories. We pool valid pre-action segments across all tasks in the batch. Each segment contributes one value of $H$. Their median remains fixed as the reference throughout training. Calibration excludes turns with no tool action, unidentifiable boundaries, $T<8$, nonfinite hidden states or collapsed centered representations. It also excludes turns with a failed matrix factorization or an invalid TLE estimate. If the first batch contains no valid segments, the implementation reports an error and stops before the first update. Otherwise, this same batch is used for training after calibration.

Calibration uses the training batch size. If the first batch contains $B_0$ tasks, it yields $8B_0$ sampled trajectories. The interaction records determine the number $n$ of valid segments. Let $I_{x,g,t}$ indicate whether turn $t$ in trajectory $g$ of task $x$ contains a valid pre-action segment. Then
\[
 n=\sum_{x=1}^{B_0}\sum_{g=1}^{8}\sum_t I_{x,g,t}.
\]
Let $b_1,\ldots,b_n$ be the log scores of these $n$ valid segments, sorted in ascending order. For even $n$, we take the arithmetic mean of the two middle values of $H$ on the original scale before taking the logarithm. We compute $H_0$ and the relative geometric signal $\phi_{g,t}$ for each turn as follows.
\begin{equation}
 \begin{aligned}
 \log H_0 &=
 \begin{cases}
 b_{m+1}, & n=2m+1,\\
 \operatorname{logaddexp}(b_m,b_{m+1})-\log 2, & n=2m,
 \end{cases}\\[2pt]
 \phi_{g,t}&=\frac{H_{g,t}-H_0}{H_{g,t}+H_0}
            =\tanh\!\left(\frac{\log H_{g,t}-\log H_0}{2}\right).
 \end{aligned}
 \label{eq:gemta-calibration}
\end{equation}
The sign of $\phi_{g,t}$ depends on whether $H_{g,t}$ is above or below $H_0$, and $|\phi_{g,t}|\leq1$. Invalid turns receive $\phi_{g,t}=0$. Their generated tokens still contribute to policy optimization.

\noindent\textbf{Turn-level advantage adjustment.}
Let $b=0,1,\ldots$ index training batches, and let $\lambda_b$ denote the modulation strength for batch $b$. Starting from the trajectory advantage $A_g$, GEMTA uses the pre-action geometric signal to compute the advantage for each turn (Fig.~\ref{fig:fig1}c).
\begin{equation}
 \widetilde A_{g,t}=
 \begin{cases}
 A_g+\lambda_b|A_g|\phi_{g,t}, & \text{valid pre-action segment},\\
 A_g, & \text{other turns}.
 \end{cases}
 \label{eq:gemta-advantage}
\end{equation}
The Qwen implementation uses a linear warm-up.
\begin{equation}
 \lambda_b=0.10\,\min(1,b/30).
 \label{eq:gemta-schedule}
\end{equation}
Batch $0$ uses the original trajectory advantage. From batch $30$ onwards, $\lambda_b=0.10$. Experiment~5 uses a constant $\lambda_b=0.10$ as its default comparison. Under either setting the adjustment is at most $0.1|A_g|$, so the turn advantage retains the sign of the trajectory advantage. For example, with $\lambda_b=0.10$ and $\phi_{g,t}=0.6$, an advantage of $+1$ increases to $+1.06$, and one of $-1$ becomes $-0.94$. A geometric score below the reference weakens reinforcement for a positive advantage and increases the penalty for a negative advantage. If all returns for a task are equal, all turn-level task advantages are zero. The KL regularizer can still contribute to the update. Sign preservation applies only to turn advantages. Reweighting can change the direction of the parameter gradient for the batch.

\noindent\textbf{Which tokens enter each calculation?}
For example, suppose a turn follows a long tool response and contains 80 reasoning tokens and 20 action tokens. Its point cloud contains 80 states. All 100 generated tokens receive the same turn advantage. If the reasoning boundaries cannot be recovered, those tokens still enter the loss with $A_g$. The preceding tool response conditions generation throughout and receives no policy loss.

\noindent\textbf{Policy update.}
All tokens generated in a turn share $\widetilde A_{g,t}$, including the reasoning tokens and the subsequent tool action. Let $\pi_\theta$, $\pi_{\mathrm{old}}$ and $\pi_{\mathrm{ref}}$ denote the current policy, the sampling snapshot and the frozen initial reference policy, respectively. For token $y_{g,t,j}$, we condition on $h_{g,t}$ and the prefix already generated in the turn. The logits $z$ over vocabulary $\mathcal V$ at the preceding position give the log probability
\[
 \ell=z[y_{g,t,j}]-\log\sum_{v\in\mathcal V}\exp(z[v]).
\]
For the same token, we cache $\ell_{\mathrm{old}}$ and $\ell_{\mathrm{ref}}$ during replay and recompute $\ell_\theta$ during each update.

Let $r=\exp(\ell_\theta-\ell_{\mathrm{old}})$ and $\Delta=\ell_{\mathrm{ref}}-\ell_\theta$. The policy objective includes a PPO\textsuperscript{25} term $U$ with clipping radius $\epsilon=0.2$ and a sampled $k_3$ estimate $K$ of KL divergence relative to the frozen reference policy. When computing $K$, we cap the argument of the exponential at $30$.
\begin{equation}
 \begin{aligned}
 U &= \min\!\left(r\widetilde A_{g,t},\,\operatorname{clip}(r,1-\epsilon,1+\epsilon)\widetilde A_{g,t}\right),\\
 K &= \exp\!\left(\min(\Delta,30)\right)-1-\Delta .
 \end{aligned}
 \label{eq:gemta-token}
\end{equation}
Only model-generated reasoning, tool actions and final answers contribute to the loss. System prompts, task instructions and environmental observations condition subsequent generation through the history. Let $N_g$ be the total number of tokens generated across the turns of trajectory $g$. The loss for one task is
\begin{equation}
 \mathcal{L}_x(\theta)=\frac{1}{G}\sum_{g=1}^{G}\frac{1}{\max(1,N_g)}
 \sum_{t,j}\left[-U_{g,t,j}+\beta K_{g,t,j}\right].
 \label{eq:gemta-loss}
\end{equation}
We first normalize by the number of generated tokens within each trajectory. We then average over trajectories for each task and finally over tasks in the batch. The objective contains no explicit length penalty.

Each batch of trajectories is used for two full-parameter AdamW updates\textsuperscript{24}. Rewards, geometric quantities, $H_0$, all advantages and the log probabilities under the sampling and reference policies remain fixed. At each update we clear the gradients and recompute $\ell_\theta$. We backpropagate only through the current policy's log probabilities for generated tokens and clip the gradient norm at $1.0$.

The initial KL coefficient is $\beta=0.01$, and the target observed KL is $q=0.02$. We average the KL estimates over generated tokens within each turn, then give all turns equal weight to obtain the observed value $\bar K$. Both updates in a batch use the same $\beta$. We record the observed KL for each update and set the coefficient for the next batch after the updates finish.
\begin{equation}
 \beta_{\mathrm{next}}=
 \begin{cases}
  \min(0.1,1.1\beta), & \bar K>1.5q,\\
  \max(0.001,\beta/1.1), & \bar K<q/1.5,\\
  \beta, & \text{otherwise}.
 \end{cases}
 \label{eq:gemta-kl}
\end{equation}
The updated policy samples new trajectories for the next batch. Both $H_0$ and $\pi_{\mathrm{ref}}$ remain fixed (Algorithm~\ref{alg:gemta}).

\noindent\begin{minipage}{\linewidth}
\refstepcounter{algorithm}\label{alg:gemta}
\hrule\medskip
\textbf{Algorithm \thealgorithm\quad Calibration, sampling and policy updates in GEMTA}\par\smallskip
\small
\textbf{Initialization.} Freeze a separate copy of the initial policy as $\pi_{\mathrm{ref}}$. Set $\beta=0.01$ and leave $H_0$ uncalibrated.\par
\textbf{For each batch of trajectories} (starting at $b=0$)\par
\begin{enumerate}
 \setlength{\topsep}{2pt}\setlength{\itemsep}{1pt}\setlength{\parsep}{0pt}
\item Fix the sampling snapshot $\pi_{\mathrm{old}}$. Independently sample eight trajectories per task. Score them with Eq.~\eqref{eq:gemta-reward} and compute the group-relative advantages $A_g$ with Eq.~\eqref{eq:gemta-group}.
\item Replay each turn without gradients and cache $\ell_{\mathrm{old}}$ and $\ell_{\mathrm{ref}}$. Compute $D,V,H$ for valid segments using Eqs.~\eqref{eq:gemta-tle-distance} to~\eqref{eq:gemta-geometry}.
\item Only at $b=0$, set $H_0$ to the median of all valid $H$ values in the batch and freeze it. If there are no valid segments, report a calibration error and stop.
\item Compute $\phi_{g,t}$ with Eq.~\eqref{eq:gemta-calibration}. Set it to zero for invalid segments and turns without a tool action. For Qwen, set $\lambda_b$ using Eq.~\eqref{eq:gemta-schedule}. Assign turn advantages with Eq.~\eqref{eq:gemta-advantage} and keep them fixed within the batch.
\item Perform two updates on this batch. For each update, recompute $\ell_\theta$ and evaluate the loss with Eqs.~\eqref{eq:gemta-token} and~\eqref{eq:gemta-loss}. Clip the gradient, apply AdamW and record the observed KL.
\item Adjust $\beta$ for the next batch using Eq.~\eqref{eq:gemta-kl}. Sample new trajectories with the updated policy.
\end{enumerate}
\smallskip\hrule
\end{minipage}

We first compare policies on external tasks. The ablations then ask three questions. Does the assignment of a signal to a particular turn matter? What do the two geometric measurements contribute? How does the advantage rule use these measurements when the trajectory performs poorly?

\Needspace{7\baselineskip}
\subsection{GEMTA improves multi-turn tool use}

\textbf{GEMTA scored above both the base policy and outcome-only GRPO in all twelve model--benchmark comparisons} (Fig.~\ref{fig:fig2}a--c). GRPO itself scored below the base policy in four of the twelve comparisons. The largest gain over GRPO was on AgentDiff, where MiniCPM rose from 12.52 to 22.76 points. Gains also occurred on benchmarks where GRPO outperformed the base policy. On AppWorld the gains were 4.80 points for Qwen3.5-4B and 3.40 for MiniCPM. On DataAgentBench they were 0.97 and 0.32 points, respectively.

\begin{figure}[!htbp]
\centering
\refstepcounter{extendedfigure}\label{edfig:minicpm-scores}
\includegraphics[width=\linewidth]{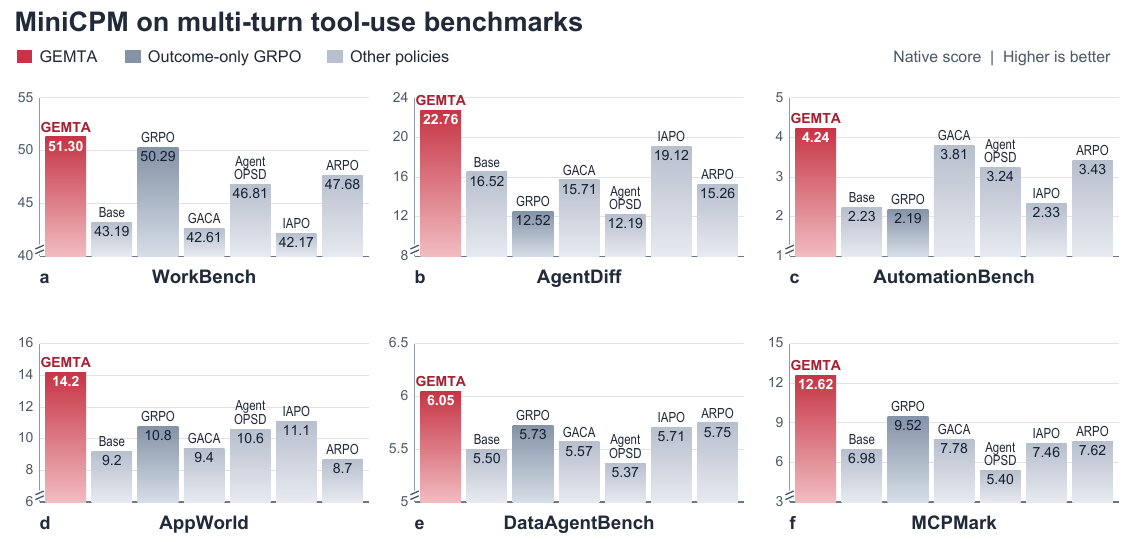}
\caption*{\textbf{Extended Data Fig.~\theextendedfigure\quad GEMTA ranks first on all six benchmarks with MiniCPM.}
Each panel compares seven policies. MCPMark covers three domains. The largest gain over outcome-only GRPO was on AgentDiff, from 12.52 to 22.76 points. Bold values mark the highest score. Axis breaks indicate nonzero origins.}
\end{figure}

\begin{figure}[H]
\centering
\includegraphics[width=0.96\linewidth,height=0.59\textheight,keepaspectratio]{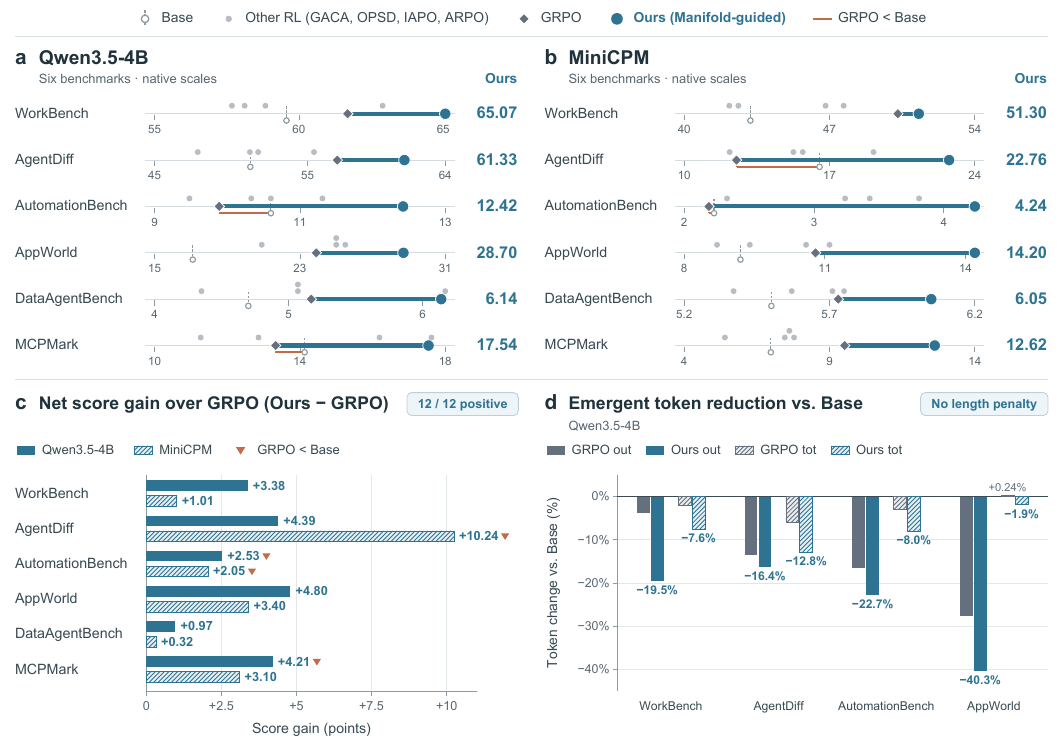}
\caption{\textbf{Geometric feedback improves multi-turn tool use in both model families.}
\textbf{a,b}, Benchmark scores for Qwen3.5-4B (\textbf{a}) and MiniCPM (\textbf{b}) on each benchmark's own scale. Open circles mark the base policy. Gray dots mark GACA, AgentOPSD (OPSD), IAPO and ARPO. Blue segments join outcome-only GRPO (diamonds) and GEMTA (Ours, blue circles). Red segments mark cases where GRPO scored below Base.
\textbf{c}, GEMTA scored above GRPO in all 12 model--benchmark comparisons. Solid bars show gains for Qwen3.5-4B and hatched bars for MiniCPM. The largest gain was 10.24 points on AgentDiff for MiniCPM. Triangles mark cases where GRPO scored below Base.
\textbf{d}, Qwen3.5-4B generated fewer output tokens with GEMTA (blue) than with GRPO (gray) on all four benchmarks with token counts. Each bar shows the percentage change from Base in output tokens (solid) or input and output tokens combined (hatched). On AppWorld, GEMTA reduced these counts by 40.3\% and 1.9\%, respectively, without an explicit length penalty.}
\label{fig:fig2}
\end{figure}

Among the seven policies evaluated with Qwen3.5-4B\textsuperscript{18}, GEMTA ranked first on four benchmarks (\hyperref[fig:benchmark-overview]{first-page overview}). GACA ranked first on DataAgentBench and ARPO on MCPMark. With MiniCPM, GEMTA ranked first on all six (Extended Data Fig.~\ref{edfig:minicpm-scores}). MCPMark scores throughout are means over Filesystem, PostgreSQL and Playwright. We report point estimates on each benchmark's own scale (Methods, Section~\ref{sec:benchmarks}).

\textbf{Qwen3.5-4B generated fewer output tokens with GEMTA than with GRPO on all four benchmarks with token counts} (Fig.~\ref{fig:fig2}a,d). GRPO had already reduced output length relative to the base policy. With GEMTA, reductions from the base policy reached 16.35\% on AgentDiff, 19.51\% on WorkBench and 22.71\% on AutomationBench. Neither objective included an explicit length penalty.

AppWorld illustrates the difference between output length and total token use. Output tokens fell by 27.6\% with GRPO and 40.3\% with GEMTA, yet including inputs reduced GEMTA's saving to 1.90\%. Total token counts with GEMTA fell on all four benchmarks relative to the base policy, most on AgentDiff (12.82\%).

The benchmark scores compare complete policies. To ask whether it matters which turn receives each reading, we varied the assignment in step~4 of Algorithm~\ref{alg:gemta}.

\subsection{Matching geometric signals to tool turns}\label{sec:assignment}

\begin{figure}[H]
\centering
\includegraphics[width=0.96\linewidth,height=0.59\textheight,keepaspectratio]{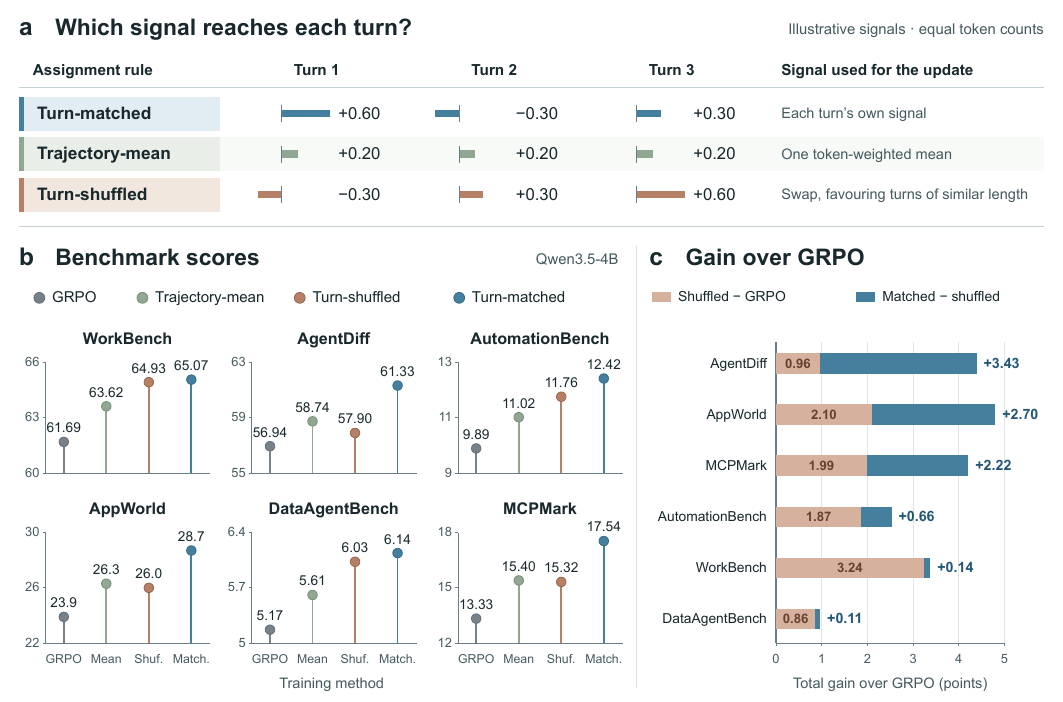}
\caption{\textbf{Matching geometric signals to their original turns gives the highest scores.}
\textbf{a}, Three turns with equal token counts illustrate the matched, mean and shuffled assignments. The mean weights each turn by its training-token count. Shuffling favors turns of similar length.
\textbf{b}, Scores of the four policies trained from Qwen3.5-4B.
\textbf{c}, Brown shows the shuffled policy's gain over GRPO. Blue shows the matched policy's margin over shuffling.}
\label{fig:fig3}
\end{figure}

We compared three assignment rules during Qwen3.5-4B training (Fig.~\ref{fig:fig3}a). Each eligible tool turn received its own reading, the trajectory's token-weighted mean, or a reading reassigned within the trajectory. Shuffling favored turns of similar length.

\textbf{Matching outscored averaging by 0.53 to 2.59 points and shuffling by 0.11 to 3.43 points across the six benchmarks} (Fig.~\ref{fig:fig3}b,c). Both controls also outscored GRPO. The mean alone gained 0.44 to 2.40 points, showing that some improvement was possible even when all eligible turns shared a single adjustment.

The gain over GRPO on AgentDiff fell from 4.39 points with matching to 0.96 after shuffling. On WorkBench it changed little, from 3.38 to 3.24 points. The mean control scored above shuffling on AgentDiff (58.74 versus 57.90) and below it on WorkBench (63.62 versus 64.93).

Shuffling preserves the readings but can change their token-weighted mean (Eq.~\eqref{eq:shuffle}). For example, two turns of 100 and 300 tokens with readings $0.6$ and $-0.2$ have a weighted mean of zero. Exchanging the readings raises it to $0.4$. The comparison with averaging holds this mean fixed on a given trajectory.

\clearpage

\noindent\textbf{What changes when the mean is held fixed?}
Consider one trajectory with advantage $A$ and $N$ generated tokens. Let $E$ be the same set of eligible tool turns under both rules, $n_t$ the number of loss tokens in turn $t$ and $N_E=\sum_{t\in E}n_t$. For $N_E>0$, set $w_t=n_t/N_E$ and $m=\sum_{t\in E}w_t\phi_t$. With $\lambda$ fixed at its value for the batch, Eq.~\eqref{eq:gemta-advantage} on $E$ becomes
\begin{equation}
 \widetilde A_t =
 A+\underbrace{\lambda |A|m}_{\text{shared adjustment}}
 +\underbrace{\lambda |A|(\phi_t-m)}_{\text{redistribution among turns}},
 \qquad \sum_{t\in E}w_t(\phi_t-m)=0 .
 \label{eq:split}
\end{equation}
Averaging retains the shared adjustment and removes the last term. Matching and averaging therefore assign the same total advantage across tokens on this trajectory. They coincide if there is only one eligible turn. With none, both leave every advantage unchanged.

\textbf{Equal total advantage can produce different gradients.} Let $s_t$ be the gradient of the mean token log probability in turn $t$, and $g$ the trajectory's contribution to the ascent gradient. At the sampling parameters, subtracting the two gradients on the same data gives
\begin{equation}
 g_{\gm}-g_{\avgturn}
  =\lambda |A|\frac{N_E}{N}\sum_{t\in E}w_t(\phi_t-m)s_t
  =\lambda |A|\frac{N_E}{N}\Cov_w(\phi,s).
 \label{eq:turn-cov}
\end{equation}
For two equally long eligible turns, this covariance is $(\phi_1-\phi_2)(s_1-s_2)/4$. If the readings coincide or the turns have identical gradients, redistribution has no effect. Whether this change helps depends on its direction. A small step favors matching to first order if the gradient difference across the batch points towards higher expected return (Methods, Eq.~\eqref{eq:align}). The benchmark scores do not measure this alignment.

\clearpage
\subsection{What the geometric score and the update rule contribute}\label{sec:features}

\begin{figure}[!htbp]
\centering
\includegraphics[width=0.96\linewidth,height=0.59\textheight,keepaspectratio]{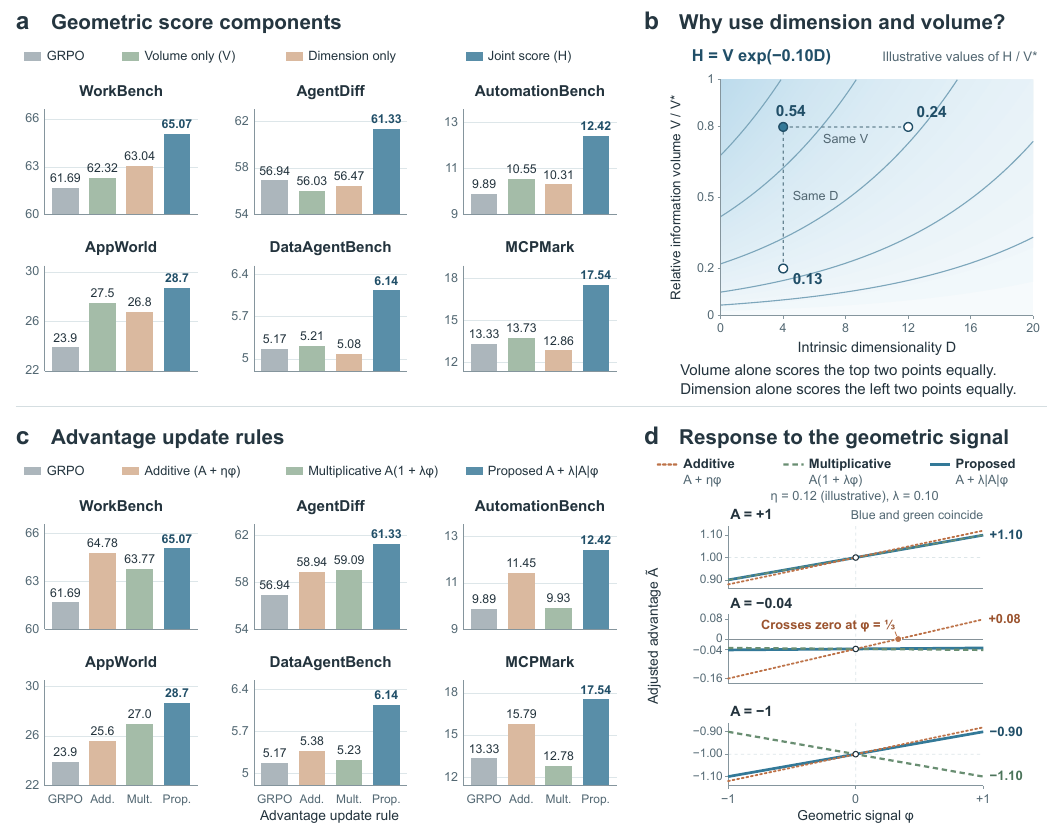}
\caption{\textbf{GEMTA scores highest in ablations of the geometric measure and the advantage update.}
\textbf{a}, On all six benchmarks, Qwen3.5-4B scored higher with the joint measure $H=V\exp(-\kappa D)$ than with information volume $V$ or dimensional compression $\exp(-\kappa D)$ alone. Each measure has its own calibrated reference $H_0$. Gray bars show outcome-only GRPO. The largest gain over the better single component was on AgentDiff, where the joint score gave 61.33 points, compared with 56.47 for compression and 56.03 for volume.
\textbf{b}, Illustrated values of $H/V^*$ at $\kappa=0.10$, with $V^*$ a reference unit of volume. At the same volume, a lower dimension gives a higher score. At the same dimension, a larger volume gives a higher score.
\textbf{c}, With the joint measure fixed, GEMTA ($A+\lambda|A|\phi$) scored above direct addition ($A+\eta\phi$) and multiplicative scaling ($A(1+\lambda\phi)$) on all six benchmarks. $A$ is the trajectory advantage and $\phi$ is the turn signal. In training, the additive coefficient was calibrated to give a mean absolute adjustment close to that of GEMTA.
\textbf{d}, Formula illustrations with $\lambda=0.10$ and $\eta=0.12$. For positive $A$, GEMTA and multiplicative scaling coincide. For $A=-1$ and $\phi=1$, GEMTA softens the penalty to $-0.90$ and multiplicative scaling increases it to $-1.10$. At $A=-0.04$, direct addition crosses zero when $\phi=1/3$.}
\label{fig:fig4}
\end{figure}

\textbf{Combining dimension and volume outscored the better single component by 0.93 to 4.86 points} (Fig.~\ref{fig:fig4}a). On AgentDiff, training with volume alone gave 56.03 points and training with compression alone gave 56.47. Both fell below GRPO at 56.94. The joint measure gave 61.33. Each condition used its own reference median from the same initial calibration trajectories.

The two measurements describe different aspects of a reasoning segment. Scaling all distances by a common factor preserves the ratios used to estimate local dimension $D$ but changes the spread measured by $V$. A segment can therefore have low dimension and still retain substantial variation along the directions it occupies.

\Needspace{7\baselineskip}
\noindent\textbf{How dimension and volume set the ordering.}
For two valid turns with the same reference $H_0$, Eqs.~\eqref{eq:gemta-geometry} and~\eqref{eq:gemta-calibration} give
\[
 \phi_i>\phi_j
 \quad\Longleftrightarrow\quad
 \log(V_i/V_j)>\kappa(D_i-D_j).
\]
At $\kappa=0.10$, one additional unit of dimension requires about 10.5\% more volume to maintain the same score (Fig.~\ref{fig:fig4}b). Changing $H_0$ preserves the ordering but affects the size of the adjustment.

In the two-turn example after Eq.~\eqref{eq:turn-cov}, reversing the order of the readings reverses the direction of the gradient difference. If both readings approach the same end of the $\tanh$ curve, their difference shrinks and redistribution has little effect on the gradient, even when the raw scores differ substantially.

\noindent\textbf{How the update treats below-average attempts.}
Holding the measurement and assignment rules fixed, we compared three ways to adjust the advantage (Fig.~\ref{fig:fig4}c,d). Direct addition of $\eta\phi_t$ can reverse an advantage close to zero. Both GEMTA and multiplicative scaling make the adjustment proportional to $|A|$. Their difference on a common trajectory is
\begin{equation}
 \widetilde A^{\gm}_t-\widetilde A^{\times}_t
 = (A+\lambda|A|\phi_t)-A(1+\lambda\phi_t)
 =2\lambda\max(-A,0)\phi_t .
 \label{eq:negative}
\end{equation}
\textbf{GEMTA and multiplicative scaling agree whenever $A\geq0$.} On a below-average attempt, a positive reading softens the penalty under GEMTA and increases it under multiplication. For $A=-1$, $\lambda=0.1$ and $\phi_t=0.6$, the two advantages are $-0.94$ and $-1.06$. A negative reading reverses this ordering. The comparison is with other attempts on the same task. With partial credit, even two unsuccessful attempts can fall on opposite sides of the group mean.

GEMTA scored higher than both alternatives on all six benchmarks. Its margin over multiplication ranged from 0.91 points on DataAgentBench to 4.76 on MCPMark, where GRPO, multiplication and GEMTA scored 13.33, 12.78 and 17.54.

Figure~\ref{fig:fig3} compares matching with averaging under the GEMTA rule. Figure~\ref{fig:fig4}c changes the rule while retaining matching. On a below-average attempt, changing the rule can alter both the total penalty and its distribution across turns (Eqs.~\eqref{eq:split} and~\eqref{eq:negative}). The score differences in Fig.~\ref{fig:fig4}c cannot separate these contributions.

\Needspace{8\baselineskip}
\subsection{Sensitivity to modulation and sampling}\label{sec:sensitivity}

\begin{figure}[!t]
\centering
\includegraphics[width=0.96\linewidth,height=0.59\textheight,keepaspectratio]{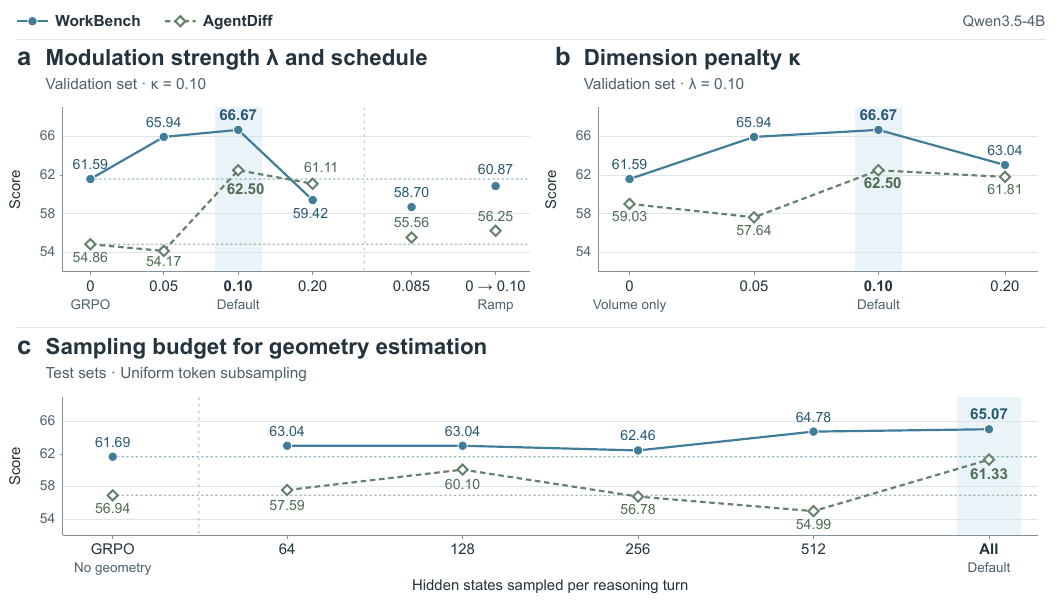}
\caption{\textbf{Sensitivity to geometric weighting and hidden-state sampling.}
Blue circles denote WorkBench and green diamonds denote AgentDiff. All panels use Qwen3.5-4B. Panels \textbf{a,b} use the WorkBench and AgentDiff validation sets (138 and 144 tasks, respectively). Panel \textbf{c} shows test scores.
\textbf{a}, At fixed $\kappa=0.10$, a constant $\lambda=0.10$ gave the highest scores on both benchmarks. $\lambda=0$ gives outcome-only GRPO. The separate controls use a fixed coefficient labeled 0.085 in the data row (see Methods) or a linear rise from zero to 0.10 over the first 10\% of training.
\textbf{b}, At fixed $\lambda=0.10$, both scores peaked at $\kappa=0.10$ among the penalties tested. At $\kappa=0$, only information volume contributes to the signal.
\textbf{c}, On both tests, the full pre-action segment (All) outperformed all four uniform sampling caps. Each cap limits the hidden states used to estimate geometry and has its own calibrated $H_0$. Generation length settings are the same across conditions. Dotted horizontal lines in \textbf{a,c} show the respective GRPO baselines.}
\label{fig:fig5}
\end{figure}

For fixed readings, $\lambda$ scales the gradient difference in Eq.~\eqref{eq:turn-cov}. Changing $\kappa$ can reorder turns. In separate validation sweeps on WorkBench and AgentDiff, both coefficients gave their highest scores at 0.10 among the values tested (Fig.~\ref{fig:fig5}a,b).

Doubling $\lambda$ to 0.20 preserved the sign of each advantage, yet the WorkBench score fell to 59.42, below GRPO at 61.59. AgentDiff fell to 61.11, still above GRPO at 54.86.

At fixed $\lambda=0.10$, increasing $\kappa$ from zero to 0.10 raised the scores by 5.08 and 3.47 points, respectively. At $\kappa=0.20$ both scores declined but remained above the scores for volume alone.

\noindent\textbf{History length and the number of measured states.}
All $L$ tokens of the preceding history condition generation. Only the $T$ reasoning tokens immediately before the action supply points for the geometric measurement. A cap $M$ retains $J=\min(T,M)$ points. The loss still covers all $n_t$ generated tokens in the turn, including the action. Each sampling condition uses its own calibration.

\textbf{The full segment gave the highest test score on both benchmarks} (Fig.~\ref{fig:fig5}c). On WorkBench the best cap, 512, gave 64.78 compared with 65.07 for the full segment. On AgentDiff the best cap, 128, gave 60.10 compared with 61.33 for the full segment. Raising the cap to 512 lowered the AgentDiff score to 54.99.

Even after a long interaction, a short reasoning segment supplies few points. For $8\leq J\leq21$, each neighborhood includes every other point under the rule $k=\min(20,J-1)$. Centering also limits the rank of the covariance matrix to at most $J-1$, constraining the volume that can be measured at a given dispersion (Methods, Section~\ref{sec:dispersion}).

\Needspace{4\baselineskip}
Sampling can change both the neighbors of each point and the ordering of turns. Even a segment shorter than the cap can receive a different adjustment if sampling longer calibration segments changes $H_0$. Figure~\ref{fig:fig5}c therefore compares training settings. It leaves open how many states suffice for a reliable estimate and how accuracy depends on the length of the preceding history.

\Needspace{8\baselineskip}
\subsection{Shared gains on 16 of 21 task subsets}\label{sec:domains}

Five benchmarks provided 21 subsets. We counted a gain as shared when both models outscored their own GRPO baselines on the same subset.

\begin{figure}[!t]
\centering
\includegraphics[width=0.965\linewidth,height=0.59\textheight,keepaspectratio]{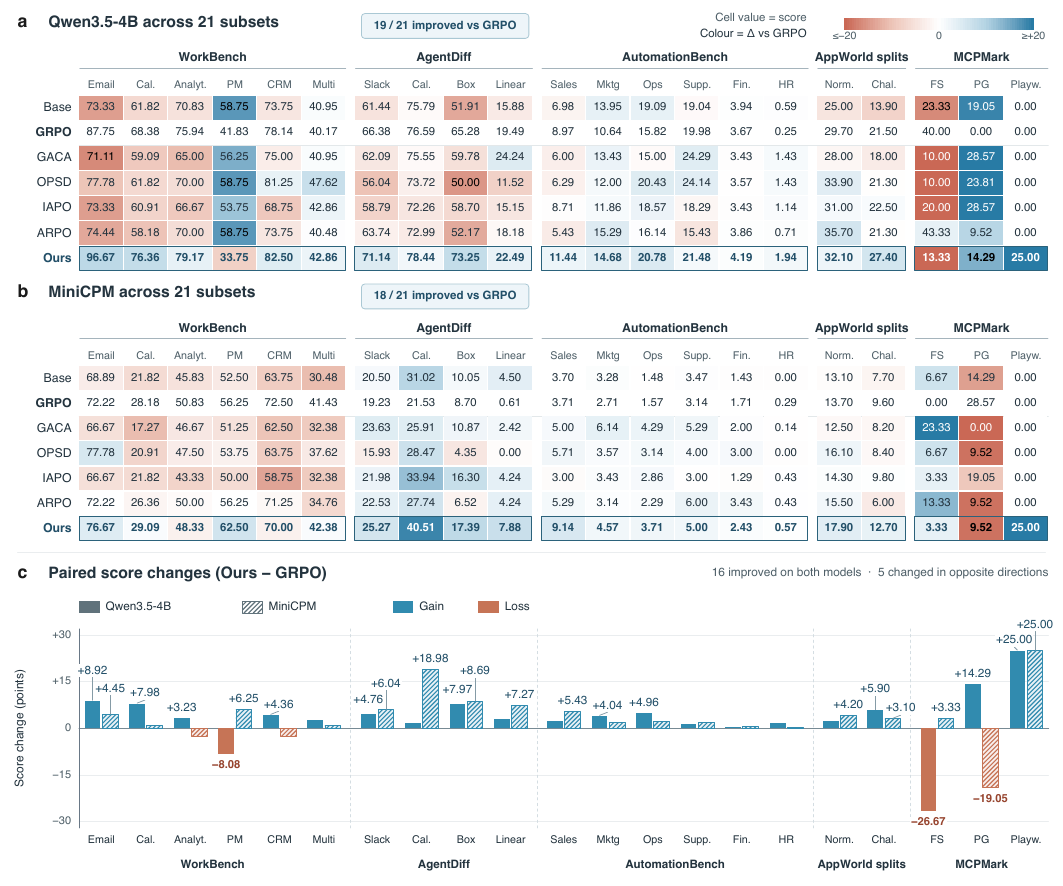}
\caption{\textbf{Both models improve over GRPO on 16 of 21 task subsets.}
\textbf{a,b}, Each cell gives a policy's score on one tool domain or an AppWorld test subset (Test-Normal or Test-Challenge). Color shows the difference from outcome-only GRPO for that model and subset, saturating at $\pm20$ points. GEMTA (Ours) scored higher than GRPO on 19 subsets for Qwen3.5-4B (\textbf{a}) and 18 for MiniCPM (\textbf{b}). OPSD denotes AgentOPSD.
\textbf{c}, Paired bars show GEMTA minus GRPO for Qwen3.5-4B (solid) and MiniCPM (hatched) across five benchmarks. Gains are blue and losses orange. On the five subsets outside the 16 shared gains, scores moved in opposite directions. On MCPMark filesystem tasks, Qwen3.5-4B fell by 26.67 points and MiniCPM gained 3.33 points.}
\label{fig:fig6}
\end{figure}

\textbf{Both models improved on all domains of AgentDiff and AutomationBench, both AppWorld subsets and three WorkBench domains} (Fig.~\ref{fig:fig6}a,b). On AppWorld Test-Challenge, Qwen3.5-4B scored 27.40 with GEMTA, 21.50 with GRPO and 13.90 before training.

On the other five subsets the two models moved in opposite directions (Fig.~\ref{fig:fig6}c). Qwen3.5-4B lost ground in project management but gained in analytics and customer relationship management. MiniCPM showed the reverse pattern. On MCPMark both models gained 25 points on Playwright. Qwen3.5-4B lost 26.67 points on Filesystem and gained 14.29 on PostgreSQL. MiniCPM gained 3.33 on Filesystem and lost 19.05 on PostgreSQL. Averaged over these last two domains, the changes were $-6.19$ points for Qwen3.5-4B and $-7.86$ for MiniCPM. The Playwright gain therefore determines the sign of both three-domain averages.

Thus a gain in the benchmark average can coexist with substantial losses in individual domains. The subset scores alone cannot identify which training updates produced those losses.

\Needspace{9\baselineskip}
\section{Discussion}

\subsection{What turn assignment changes}\label{sec:value}

GEMTA outscored outcome-only training in both model families. On Qwen, assigning the trajectory mean to every eligible turn improved scores on all six benchmarks. Matching improved them further. For a given trajectory, the mean sets the total adjustment, and deviations from it determine how that total is distributed (Eq.~\eqref{eq:split}).

Consider an agent that finds the right meeting but edits the wrong field. If the attempt earns a below-average return, the turn with the higher reading receives the smaller penalty per token. The return alone gives no indication of whether retrieval or editing deserves the smaller penalty.

\textbf{A signal can guide learning across turns without ranking alternative actions at a given turn.} Suppose every retrieval receives the same reading and every edit receives a different, fixed reading. The two stages can then contribute differently to the update, even though the signal cannot distinguish two edits from the same history. The eight attempts in Algorithm~\ref{alg:gemta} start from the same state, but their histories can diverge after the first action. The benchmark scores leave open whether a higher reading predicts a better choice from the same history.

\Needspace{4\baselineskip}
Matching exceeded shuffling by 3.43 points on AgentDiff and 0.14 on WorkBench. The scores cannot tell us how many readings moved, how much the token-weighted mean changed or how the turns contributed to the gradient. Reasoning length, token entropy and token likelihood could also explain some of the variation in the signal.

\subsection{Relation to other forms of credit assignment}

Human process supervision labels intermediate reasoning steps\textsuperscript{15}. VinePPO and ProVer estimate value from continuations\textsuperscript{28,29}, whereas GiGPO compares actions taken from recurrent states\textsuperscript{30}. Other approaches use entropy to allocate sampling effort, combine local and trajectory feedback, or learn by self-distillation\textsuperscript{31--33}. Information-aware and influence-aware policy optimization use information about the answer or dependencies among actions\textsuperscript{34,35}.

FlowTracer traces attention paths to the answer\textsuperscript{36}. SHEAR compares hidden-state distributions across attempts with different outcomes\textsuperscript{37}. ProcessLID uses local intrinsic dimension to assess reasoning steps\textsuperscript{38}. GEMTA combines local dimension with the spread of states across a single reasoning segment. Once calibrated, it can compute the reading before the tool responds. The sign of the training advantage still comes from comparing completed attempts. The policy can thus use an internal signal to weight its updates without making that signal the criterion for success\textsuperscript{21}.

\subsection{Scope and limitations}

The twelve comparisons share models and benchmarks. They are not independent training replicates. The aggregate tables do not provide run-level variation or paired task outcomes, so small margins, including 0.11 points over shuffling on DataAgentBench, warrant caution. Only \mbox{Qwen3.5-4B} was used for the assignment and update ablations.

Shorter outputs could reflect fewer calls, less reasoning per call, or both. Distinguishing these possibilities requires tool records alongside generated text\textsuperscript{22}. Assessing computational cost also requires timings for generation, replay and geometric estimation\textsuperscript{23}.

Whether such weighting helps in other settings with verifiable outcomes, such as proof search\textsuperscript{26} or adaptive materials discovery\textsuperscript{27}, remains open.

The clearest evidence for turn-level credit assignment comes from the comparison with averaging. On a given trajectory, matching preserves the total advantage yet can change how each turn contributes to the gradient. Of the three assignments tested on Qwen, matching scored highest on all six benchmarks.

\section{Methods}

\subsection{Models, training and baseline policies}\label{sec:training}

For Qwen3.5-4B and MiniCPM, we compared seven policies on the same external benchmarks. Base denotes the model before training. GRPO and GEMTA use the same trajectory return and group normalization. Setting $\lambda=0$ in Eq.~\eqref{eq:gemta-advantage} recovers the GRPO advantage. We retain the recorded labels GACA, AgentOPSD, IAPO and ARPO for the other baselines. The records omit code identifiers and do not distinguish between the two methods called IAPO (refs.~34,35). All ablations in Figs.~\ref{fig:fig3}--\ref{fig:fig5} used Qwen3.5-4B.

\noindent\textbf{Implementation checks for Qwen.}
In Algorithm~\ref{alg:gemta}, each valid segment contributes one reading to the initial median regardless of length. Batch~0 also supplies two updates with $\lambda_0=0$. Invalid segments retain their original advantages and their tokens remain in the loss denominator. On the second update, the current log probabilities are recomputed while the sampling probabilities, geometric readings, advantages and KL coefficient remain fixed.

\Needspace{4\baselineskip}
The loss weights tokens equally within a trajectory. The KL statistic first averages over tokens in each turn and then over turns equally. The implementation notes do not specify how the two observed KL values are combined for Eq.~\eqref{eq:gemta-kl}. The 30-batch schedule in Eq.~\eqref{eq:gemta-schedule} is distinct from the validation schedules in experiment~5.

\Needspace{6\baselineskip}
\subsection{Benchmarks, metrics and aggregation}\label{sec:benchmarks}

Training uses the return in Eq.~\eqref{eq:gemta-reward}. For evaluation we report scores on each benchmark's own scale. We summarize how the subset scores combine below. The records do not specify exact benchmark releases or task identifiers.

\begin{itemize}\setlength{\itemsep}{1pt}\setlength{\parsep}{0pt}
\item \textbf{WorkBench}\textsuperscript{19} contains 690 workplace tasks covering email, calendars, analytics, project management, customer relationship management and tasks spanning multiple domains. Overall accuracy weights each domain by its task count.
\item \textbf{AgentDiff}\textsuperscript{39} covers the Slack, Calendar, Box and Linear tool domains. The overall score is the unweighted mean of the four domain scores.
\item \textbf{AutomationBench}\textsuperscript{40} measures partial credit across six business domains covering sales, marketing, operations, support, finance and human resources. The unweighted mean across domains reproduces the overall scores in the experimental record to the reported precision.
\item \textbf{AppWorld}\textsuperscript{20} evaluates task goal completion. Test-Normal contains 168 tasks and Test-Challenge contains 417. The overall score for all 585 tasks weights each subset by its task count.
\item \textbf{DataAgentBench}\textsuperscript{41} reports an overall score for multi-step data analysis tasks.
\item \textbf{MCPMark}\textsuperscript{42} is restricted here to three domains. We average Filesystem, PostgreSQL and Playwright equally. The score refers only to this subset.
\end{itemize}

\noindent\textbf{Score differences and token counts.}
We subtract each model's GRPO score from its GEMTA score. Of the six benchmarks, five report subset scores, giving $6+4+6+2+3=21$ comparisons per model (Fig.~\ref{fig:fig6}). A shared gain requires a positive difference for both models on the same subset.

For Fig.~\ref{fig:fig2}d, the percentage change in token count for policy $m$ is $100(N_m/N_{\mathrm{Base}}-1)\%$. We calculate this separately for all output tokens and for input and output tokens combined. The Qwen records give relative changes on WorkBench, AgentDiff, AutomationBench and AppWorld. Absolute counts per task are unavailable.

\Needspace{6\baselineskip}
\subsection{Ablation protocols}

The Qwen ablations used the same base model, training data and task return. Experiments~2--4 report test scores on all six benchmarks. Experiments~5 and~6 use the designated validation sets for WorkBench (138 tasks) and AgentDiff (144 tasks). Experiment~7 reports test scores on these two benchmarks. Task lists were unavailable for checking overlap between splits.

\noindent\textbf{Geometric components (experiment~2, Fig.~\ref{fig:fig4}a).}
We used $V$, $\exp(-\kappa D)$ or $V\exp(-\kappa D)$ in Eq.~\eqref{eq:gemta-calibration}. Each measure had its own median $H_0$, computed from the same initial calibration trajectories and held fixed thereafter. The advantage rule was identical across conditions.

\noindent\textbf{Turn assignment (experiment~3, Fig.~\ref{fig:fig3}).}
The matched policy uses each tool turn's own $\phi_t$. The mean control replaces it with $m$ in Eq.~\eqref{eq:split}, weighting turns by the number of generated tokens that contribute to the loss. The shuffled control reassigns the readings among tool turns of the same trajectory, favoring pairs of similar length. Actions and observations remain in their original order. All conditions use the original advantage for final answers.

The records do not specify how each control treated invalid measurements. Equations~\eqref{eq:split} and~\eqref{eq:turn-cov} require a common eligible set. They apply if both rules include all tool turns with invalid readings set to zero before averaging, or if both exclude invalid turns and leave their advantages unchanged.

\Needspace{4\baselineskip}
\noindent\textbf{Advantage rules (experiment~4, Fig.~\ref{fig:fig4}c,d).}
With the joint score and matched assignment, we compared GRPO ($A$), direct addition ($A+\eta\phi$), multiplication ($A(1+\lambda\phi)$) and GEMTA ($A+\lambda|A|\phi$). We chose $\eta$ on the calibration set to match GEMTA's mean absolute adjustment as closely as possible. The value $\eta=0.12$ in panel~d illustrates the formula. The calibrated training value and the frequency of sign changes were not recorded.

\Needspace{6\baselineskip}
\noindent\textbf{Strength and dimension penalty (experiments~5 and~6, Fig.~\ref{fig:fig5}a,b).}
Experiment~5 held $\kappa=0.10$ and compared constant strengths $\lambda=0,0.05,0.10,0.20$, an additional fixed control and a linear warm-up from zero to 0.10 over the first 10\% of training, followed by a constant 0.10. For the additional control, panel~a follows the data row (0.085). The original caption gives 0.095. Experiment~6 fixed $\lambda=0.10$ and tested $\kappa=0,0.05,0.10,0.20$, recalibrating $H_0$ on the same initial trajectories. Setting $\kappa=0$ retains volume alone, whereas setting $\lambda=0$ removes the entire adjustment.

\noindent\textbf{Sampling budget (experiment~7, Fig.~\ref{fig:fig5}c).}
We compared GRPO, the full segment and caps of 64, 128, 256 and 512 states. If $T>M$, we selected $M$ states at uniform intervals in generation order. Otherwise we retained all $T$. We recomputed the neighbor count, dimension and volume from the retained states and recalibrated $H_0$ for each setting. Generation limits and token inclusion in the loss stayed fixed. The training records contain no runtime or peak memory measurements.

\Needspace{7\baselineskip}
\subsection{How assignment affects the policy gradient}\label{sec:grad}

\noindent\textbf{A common batch.}
Compare the ascent gradients at the sampling parameters $\theta_0=\theta_{\rm old}$ on identical trajectories. The KL term cancels in the difference. The probability ratio in Eq.~\eqref{eq:gemta-token} equals one, inside the clipping interval. With the advantages held fixed, the policy term of the ascent gradient for a nonempty trajectory is
\begin{equation}
 g_{\rm policy}=\frac{1}{N}\sum_t n_t\widetilde A_t s_t,\qquad
 s_t=\left.\frac{1}{n_t}\sum_{j=1}^{n_t}
 \nabla_\theta\log\pi_\theta(y_{t,j}\mid h_t,y_{t,<j})\right|_{\theta_0}.
 \label{eq:turn-score}
\end{equation}
We omit turns with no loss tokens. An empty trajectory contributes zero. Matching and averaging differ only on $E$, where their advantage difference is $\lambda|A|(\phi_t-m)$. Substitution gives Eq.~\eqref{eq:turn-cov} because $\sum_{t\in E} w_t(\phi_t-m)=0$.

\Needspace{10\baselineskip}
\noindent\textbf{When can redistribution help?}
Let $F(\theta)$ denote the expected return on target tasks. Assume $F$ is twice continuously differentiable near $\theta_0$ and set $u_t=\langle\nabla F(\theta_0),s_t\rangle$. Write $G_j$ for the batch ascent gradient under rule $j$, including the common KL term, and $\batchavg{\cdot}$ for the average over trajectories and tasks in the loss. A first-order expansion for a step of size $\alpha$ gives
\begin{equation}
 F(\theta_0+\alpha G_{\gm})-F(\theta_0+\alpha G_{\avgturn})
 =\alpha\lambda\batchavg{|A|\frac{N_E}{N}\Cov_w(\phi,u)}
 +O(\alpha^2).
 \label{eq:align}
\end{equation}
We take the contribution to the difference to be zero when $N_E=0$. A positive first-order term requires a positive weighted average of the covariances between the readings and the directional derivatives $u_t$ when $\lambda>0$. This comparison concerns a single gradient step at $\theta_0$. Gradient clipping, adaptive AdamW moments and the second update at changed parameters prevent extrapolation to the final score difference.

\noindent\textbf{What shuffling preserves.}
For $N_E>0$, let $\sigma$ permute the readings on $E$ and write $m_\sigma=\sum_{t\in E}w_t\phi_{\sigma(t)}$. The unweighted mean is unchanged. Subtracting the mean turn length $\bar n=N_E/|E|$ from each token count therefore gives
\begin{equation}
 m_\sigma-m
 =\frac{1}{N_E}\sum_{t\in E}(n_t-\bar n)(\phi_{\sigma(t)}-\phi_t).
 \label{eq:shuffle}
\end{equation}
For an exchange between turns $i$ and $j$, the change is $(n_i-n_j)(\phi_j-\phi_i)/N_E$. Exchanges between equally long turns preserve the shared adjustment in Eq.~\eqref{eq:split}. Experiment~3 favored similar lengths, which limits the effect of a given exchange but leaves its sign and size dependent on the actual pair. The recorded scores do not reveal how much the shared adjustment changed.

\Needspace{10\baselineskip}
\subsection{How sampling constrains information volume}\label{sec:dispersion}

Center the $J$ retained states on their own mean and set $C=Z^\top Z/J$. Let $q=\operatorname{tr}C$ and let $\mu_1,\ldots,\mu_r$ be the positive eigenvalues of $C$. For a nondegenerate segment, Eq.~\eqref{eq:gemta-geometry} and concavity of the logarithm give
\begin{equation}
 V=\tfrac12\sum_{j=1}^{r}\log(1+d\mu_j)
 \leq \tfrac r2\log(1+dq/r),\qquad r\leq\min(d,J-1).
 \label{eq:rank-bound}
\end{equation}
Equality in the volume bound holds when the positive eigenvalues are equal. At fixed total dispersion $q$, retaining more states can raise the upper bound by allowing a higher rank. The observed volume need not increase, because sampling also changes the dispersion and its distribution across directions.

\Needspace{7\baselineskip}

\subsection{Score verification and reproducibility}\label{sec:reproduction}

\noindent\textbf{Consistency of overall scores.}
For Qwen3.5-4B with GEMTA on AppWorld, the summary table reports 28.00 and experiments~2--4 report 28.70. Weighting the displayed subset scores gives $(168\times32.1+417\times27.4)/585\simeq28.75$. Rounding the subset scores to one decimal place is consistent with 28.70 but cannot account for 28.00. We use 28.70 throughout. The gain over GRPO (23.90) is 4.80 points, or 4.10 with the summary value. On AgentDiff we use the base score of 51.26 from the execution analysis, compared with 51.25 in the summary. Neither discrepancy changes the direction of the comparisons.

\noindent\textbf{Scope of reproduction.}
The Qwen implementation notes specify sampling, calibration and policy updates. The TLE normalization and aggregation in Eqs.~\eqref{eq:gemta-tle-local} and~\eqref{eq:gemta-tle} follow ref.~10 and could not be verified against training code. The records do not identify the checkpoint evaluated on each benchmark or establish whether one checkpoint served all six. Without training, validation and test task lists we cannot verify separation by task or template, or infer transfer to unseen environments.

Exact reproduction would also require the MiniCPM variant, model and tokenizer revisions, code versions, learning rate and schedule, batch size and count, seeds, repetitions, numerical precision and hardware. The records lack prompt and tool templates, environment and verifier versions, task-specific reward rules, evaluation decoding settings, interaction and generation limits, attempts per evaluation task, valid calibration counts, actual shuffle permutations and per-task outputs.

\Needspace{8\baselineskip}
\pdfbookmark[1]{References}{bibliography}
\section*{References}
\begingroup
\fontsize{9.6}{11.35}\selectfont
\interlinepenalty=10000
\begin{enumerate}[leftmargin=2.15em,labelsep=0.5em,itemsep=1.4pt,parsep=0pt]

\item Chollet, F. On the measure of intelligence. Preprint at \url{https://arxiv.org/abs/1911.01547} (2019).

\item Liang, P. et al. Holistic evaluation of language models. \href{https://openreview.net/forum?id=iO4LZibEqW}{\textit{Trans. Mach. Learn. Res.}} (2023).

\item Mondorf, P. \& Plank, B. Beyond accuracy: evaluating the reasoning behavior of large language models—a survey. In \href{https://openreview.net/forum?id=Lmjgl2n11u}{\textit{Proc. Conference on Language Modeling}} (2024).

\item Ciceri, S. et al. Inversion dynamics of class manifolds in deep learning reveals tradeoffs underlying generalization. \textit{Nat. Mach. Intell.} \textbf{6}, 40–47 (2024).

\item Dreyer, M. et al. Mechanistic understanding and validation of large AI models with SemanticLens. \textit{Nat. Mach. Intell.} \textbf{7}, 1572–1585 (2025).

\item Ansuini, A., Laio, A., Macke, J. H. \& Zoccolan, D. Intrinsic dimension of data representations in deep neural networks. \textit{Adv. Neural Inf. Process. Syst.} \textbf{32} (2019).

\item Ma, Y. et al. Unveiling and mitigating generalized biases of DNNs through the intrinsic dimensions of perceptual manifolds. \href{https://doi.org/10.1109/TPAMI.2024.3510048}{\textit{IEEE Trans. Pattern Anal. Mach. Intell.}} \textbf{47}, 2237–2244 (2025).

\item Ma, Y. et al. Predicting and enhancing the fairness of DNNs with the curvature of perceptual manifolds. \textit{IEEE Trans. Pattern Anal. Mach. Intell.} \textbf{47}, 3394–3411 (2025).

\item Wright, J., Ma, Y., Mairal, J., Sapiro, G., Huang, T. S. \& Yan, S. Sparse representation for computer vision and pattern recognition. \textit{Proc. IEEE} \textbf{98}, 1031–1044 (2010).

\item Ma, Y. et al. Reasoning emerges from constrained inference manifolds in large language models. Preprint at \url{https://arxiv.org/abs/2605.08142} (2026).

\item Guo, D. et al. DeepSeek-R1 incentivizes reasoning in LLMs through reinforcement learning. \textit{Nature} \textbf{645}, 633–638 (2025).

\item Shao, Z. et al. DeepSeekMath: Pushing the limits of mathematical reasoning in open language models. Preprint at \url{https://arxiv.org/abs/2402.03300} (2024).

\item Wei, J. et al. Chain-of-thought prompting elicits reasoning in large language models. \textit{Adv. Neural Inf. Process. Syst.} \textbf{35}, 24824–24837 (2022).

\item Sutton, R. S. \& Barto, A. G. \textit{Reinforcement Learning: An Introduction} 2nd edn (MIT Press, 2018).

\item Lightman, H. et al. Let's verify step by step. In \textit{Proc. International Conference on Learning Representations} (2024).

\item Amsaleg, L. et al. Intrinsic dimensionality estimation within tight localities. In \textit{Proc. SIAM International Conference on Data Mining}, 181–189 (2019).

\item Facco, E., d'Errico, M., Rodriguez, A. \& Laio, A. Estimating the intrinsic dimension of datasets by a minimal neighborhood information. \textit{Sci. Rep.} \textbf{7}, 12140 (2017).

\item Qwen Team. Qwen3.5-4B model card. \url{https://huggingface.co/Qwen/Qwen3.5-4B} (2026).

\item Styles, O., Miller, S., Cerda-Mardini, P., Guha, T., Sanchez, V. \& Vidgen, B. WorkBench: a benchmark dataset for agents in a realistic workplace setting. In \href{https://openreview.net/forum?id=4HNAwZFDcH}{\textit{Proc. Conference on Language Modeling}} (2024).

\item Trivedi, H. et al. AppWorld: A controllable world of apps and people for benchmarking interactive coding agents. In \textit{Proc. Annual Meeting of the Association for Computational Linguistics} (2024).

\item Goodhart, C. A. E. Problems of monetary management: the UK experience. In \textit{Monetary Theory and Practice}, 91–121 (Macmillan, 1984).

\item Turpin, M., Michael, J., Perez, E. \& Bowman, S. R. Language models don't always say what they think: unfaithful explanations in chain-of-thought prompting. \href{https://proceedings.neurips.cc/paper_files/paper/2023/hash/ed3fea9033a80fea1376299fa7863f4a-Abstract-Conference.html}{\textit{Adv. Neural Inf. Process. Syst.}} \textbf{36}, \mbox{74952--74965 (2023)}.

\item Snell, C., Lee, J., Xu, K. \& Kumar, A. Scaling LLM test-time compute optimally can be more effective than scaling parameters for reasoning. In \href{https://proceedings.iclr.cc/paper_files/paper/2025/hash/1b623663fd9b874366f3ce019fdfdd44-Abstract-Conference.html}{\textit{Proc. International Conference on Learning Representations}}, \mbox{10131--10165 (2025)}.

\item Loshchilov, I. \& Hutter, F. Decoupled weight decay regularization. In \textit{Proc. International Conference on Learning Representations} (2019).

\item Schulman, J., Wolski, F., Dhariwal, P., Radford, A. \& Klimov, O. Proximal policy optimization algorithms. Preprint at \url{https://arxiv.org/abs/1707.06347} (2017).

\item Yang, K. et al. LeanDojo: Theorem proving with retrieval-augmented language models. \textit{Adv. Neural Inf. Process. Syst.} \textbf{36} (2023). \url{https://doi.org/10.52202/075280-0944}.

\item Xue, D. et al. Accelerated search for materials with targeted properties by adaptive design. \textit{Nat. Commun.} \textbf{7}, 11241 (2016). \url{https://doi.org/10.1038/ncomms11241}.

\item Kazemnejad, A. et al. VinePPO: Refining credit assignment in RL training of LLMs. \textit{Proc. Mach. Learn. Res.} \textbf{267} (2025). \url{https://proceedings.mlr.press/v267/kazemnejad25a.html}.
\item Jung, D. et al. Targeting pivotal decisions for credit assignment in agentic reinforcement learning. Preprint at \url{https://arxiv.org/abs/2609.36178} (2026).
\item Feng, L., Xue, Z., Liu, T. \& An, B. Group-in-group policy optimization for LLM agent training. \textit{Adv. Neural Inf. Process. Syst.} \textbf{38} (2025).
\item Dong, G. et al. Agentic reinforced policy optimization. In \href{https://proceedings.iclr.cc/paper_files/paper/2026/hash/1c58e53bdf1fb045440256fd567531ae-Abstract-Conference.html}{\textit{Proc. International Conference on Learning Representations}}, \mbox{16981--17017} (2026).
\item Liang, T. et al. Granularity-adaptive credit assignment for long-horizon LLM agent reinforcement learning. Preprint at \url{https://arxiv.org/abs/2609.12424} (2026).
\item Wang, Z.-H. et al. AgentOPSD: Recursive self-distillation for agentic reinforcement learning. Preprint at \url{https://arxiv.org/abs/2608.05987} (2026).
\item He, Y. et al. IAPO: Information-aware policy optimization for token-efficient reasoning. \textit{Proc. Mach. Learn. Res.} \textbf{306} (2026). \url{https://proceedings.mlr.press/v306/he26ba.html}.
\item Ren, B., Mao, Y., Yang, Y. \& Que, W. IAPO: Influence-aware policy optimization for credit assignment in multi-turn service agents. Preprint at \url{https://arxiv.org/abs/2608.24588} (2026).
\item Dong, Z. et al. How does reasoning flow? Tracing attention-induced information flow for targeted RL in LLMs. \textit{Proc. Mach. Learn. Res.} \textbf{306}, 25900--25921 (2026).
\item Chen, X. et al. Hidden states know where reasoning diverges: Credit assignment via span-level Wasserstein distance. Preprint at \url{https://arxiv.org/abs/2604.23318} (2026).
\item Bai, L., Yin, F., Sun, J. \& Chang, K.-W. ProcessLID: Step-wise internal reward in LLM reasoning via local intrinsic dimension. Preprint at \url{https://arxiv.org/abs/2612.12665} (2026).
\item Pyskło, H. M., Zhuravel, A. \& Watson, P. D. Agent-Diff: Benchmarking LLM agents on enterprise API tasks via code execution with state-diff-based evaluation. In \href{https://doi.org/10.1145/3770855.3817555}{\textit{Proc. 32nd ACM SIGKDD Conference on Knowledge Discovery and Data Mining}} Vol.~2, \mbox{9707--9717} (2026).
\item Clifton, A. M. Introducing AutomationBench. \textit{Zapier} (20 April 2026). \newline\url{https://zapier.com/blog/introducing-automationbench/}.
\item Ma, R. et al. Can AI agents answer your data questions? A benchmark for data agents. In \href{https://aclanthology.org/2026.emnlp-main.1872/}{\textit{Proc. Conference on Empirical Methods in Natural Language Processing}}, \mbox{42651--42677} (2026).
\item Wu, Z. et al. MCPMark: A benchmark for stress-testing realistic and comprehensive MCP use. In \href{https://proceedings.iclr.cc/paper_files/paper/2026/hash/8138d211ce8790fdfbeeeb9781838a37-Abstract-Conference.html}{\textit{Proc. International Conference on Learning Representations}}, \mbox{79852--79895} (2026).
\end{enumerate}
\endgroup
\end{document}